%% file: main.tex
\PassOptionsToPackage{table}{xcolor}

\documentclass[10pt,twocolumn,letterpaper]{article}

\usepackage[pagenumbers]{cvpr}

\input{preamble}
\usepackage{array}

\definecolor{cvprblue}{rgb}{0.21,0.49,0.74}
\usepackage[pagebackref,breaklinks,colorlinks,allcolors=cvprblue]{hyperref}

\title{Turn or Move? Vision-Language Models Cannot Tell When the Camera Does Both}

\author{Hung-Jen Chen$^{1}$ \quad Yu-Min Wang$^{1}$ \quad Sheng-Wei Fan$^{1}$ \quad Chun-Yi Lee$^{2}$\\
$^{1}$National Tsing Hua University \quad  $^{2}$National Taiwan University\\
{\tt\small andyqmongo@gapp.nthu.edu.tw}}

\begin{document}
\twocolumn[{\renewcommand\twocolumn[1][]{#1}\maketitle
\begin{center}
  \captionsetup{type=figure}
  \includegraphics[width=\textwidth]{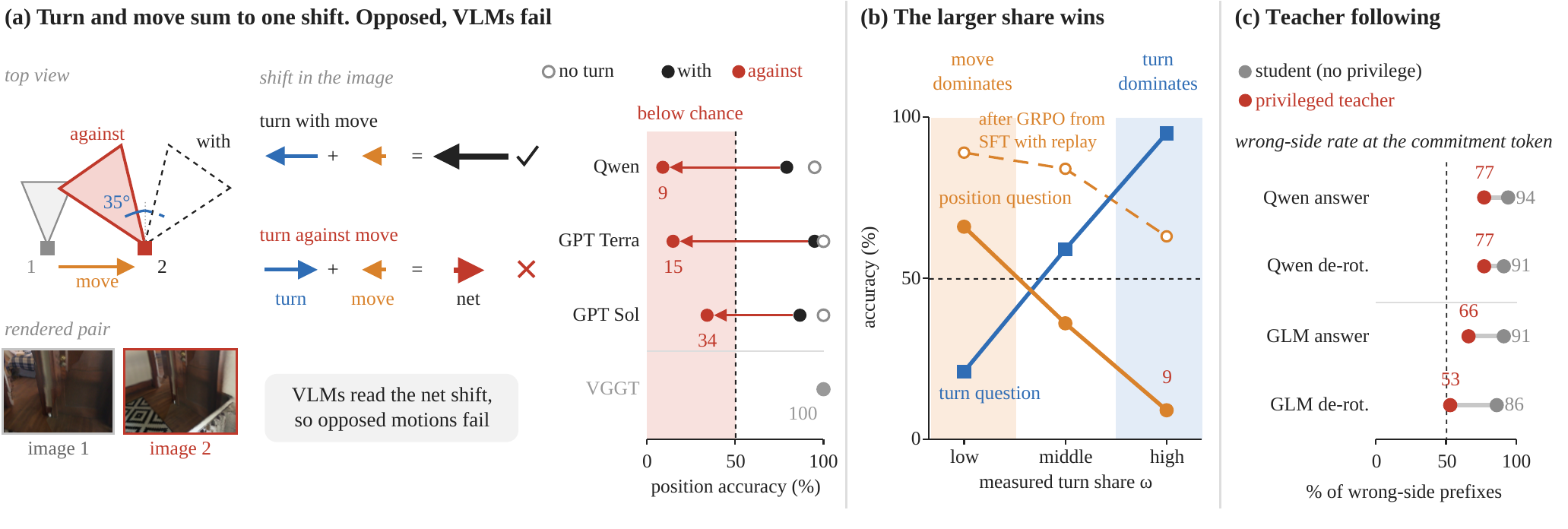}

    \captionof{figure}{VLMs answer camera questions as if they read only the net image shift, and training on answers moves this shortcut without removing it. (a) On rendered scenes a 35\textdegree{} turn against the translation drives Qwen3.5-9B and both GPT-6.1 models below chance, while a pose network (VGGT) stays perfect. (b) Qwen3.5-9B on held-out conflict pairs in thirds of the measured turn share $\omega$. The motion with the larger share of the shift wins both questions, so position accuracy falls below chance where the turn dominates, and it still falls there after GRPO from SFT with replay. (c) Teacher following on the stock weights. At the commitment token of a wrong student prefix, the privileged teacher given the answer still names the student's side on most prefixes, less often than the student itself. Lower is better.}
  \label{fig:overview}
\end{center}
}]

\input{sec/0_abstract}

\input{sec/1_intro}
\input{sec/2_related}
\input{sec/sec_theory}
\input{sec/3_shortcut}

\input{sec/5_training}
\input{sec/7_lessons}
\clearpage
\input{sec/9_llm_statement}

{
    \small
    \bibliographystyle{ieeenat_fullname}
    \bibliography{main}
}

\clearpage
\setcounter{page}{1}
\setcounter{table}{0}\setcounter{figure}{0}
\renewcommand{\thetable}{A.\arabic{table}}
\renewcommand{\theHtable}{supp.A.\arabic{table}}
\newpage
\twocolumn[{\centering
  {\Large\textbf{\thetitle}\\ \vspace{0.5em}Supplementary Material\\}
  \vspace{1.0em}
  \input{sec_analysis/supp_symbols_title}
  \vspace{1.2em}}]
\appendix
\counterwithin{table}{section}
\counterwithin{figure}{section}
\renewcommand{\theHtable}{supp.\thetable}
\renewcommand{\theHfigure}{supp.\thefigure}
\input{sec_analysis/supp_body}

\end{document}

%% file: preamble.tex
\usepackage[normalem]{ulem}
\usepackage{xspace}
\usepackage{graphicx}
\usepackage{booktabs}
\usepackage{multirow}
\usepackage{amsmath,amssymb,amsthm}
\usepackage{xcolor}

\graphicspath{{./}{CVPR-7-arxiv-1212/}}
\newtheorem{proposition}{Proposition}
\newtheorem{lemma}{Lemma}

\newcommand{\bench}{CamShortcut\xspace}

\usepackage{tabularx}
\newcolumntype{L}[1]{>{\raggedright\arraybackslash\hsize=#1\hsize}X}

\usepackage[table]{xcolor}
\definecolor{badbg}{HTML}{F6D5D1}   %
\definecolor{refbg}{gray}{0.93}     %
\definecolor{goodbg}{HTML}{D9EFDD}  %
\newcommand{\bc}[1]{\cellcolor{badbg}#1}
\newcommand{\gc}[1]{\cellcolor{goodbg}#1}
\newcommand{\shadecell}[2]{\setbox0\hbox{#2}\makebox[\wd0]{\setlength{\fboxsep}{0pt}\colorbox{#1}{\strut\hspace{\tabcolsep}\copy0\hspace{\tabcolsep}}}}
\newcommand{\bcx}[1]{\shadecell{badbg}{#1}}
\newcommand{\gcx}[1]{\shadecell{goodbg}{#1}}
\newcommand{\gr}[1]{\cellcolor{refbg}#1}
\newcommand{\legendbox}[2]{{\setlength{\fboxsep}{1pt}\smash{\colorbox{#1}{\strut #2}}}}
\newcommand{\best}[1]{\textbf{#1}}
\newcommand{\second}[1]{\underline{#1}}

%% file: sec/0_abstract.tex
\begin{abstract}
Vision-language models (VLMs) are trained and scored on how the camera moved between two views. A camera turn and a sideways translation both shift the image. Strong VLMs answer as if they read only the side of the net image shift. Benchmark accuracy hides this shortcut, because the net shift is correct whenever the two motions go to the same side. We model the shortcut, derive testable predictions and test them on \bench, labeled from ground-truth poses on ScanNet and ARKitScenes. It holds motion-matched pairs and rendered or warped views that change only the turn. On pairs matched in motion, all four strong VLMs lose at least 17.8 points when the turn and the translation disagree. A rendered turn against the translation drives their position answers below chance, and all four give both questions the same side on most such pairs. GPT-6.1 Sol partly separates the two motions on real conflict pairs. The pose network VGGT answers nearly every rendered pair. Answer-only fine-tuning on pose-labelled pairs reduces this gap for Qwen3.5-9B from 33.0 to 6.7 points, without raising accuracy on MindCube's four-option move items. Fine-tuning on MindCube and GRPO from the base model at 48 updates both leave the shortcut in place. On-policy self-distillation trains the model toward its own predictions made with the answer in view. We also find teacher following: at the token where a wrong student first names a side, the teacher, the same model with the answer in view, still prefers that side on most prefixes, because the written prefix outweighs the privilege. The teacher's own continued answer, in contrast, mostly recovers. Camera benchmarks should report the gap between motion-matched pairs whose motions agree and disagree, position accuracy where the turn dominates, and the effect of changing only the turn.
\end{abstract}

%% file: sec/1_intro.tex
\section{Introduction}
\label{sec:intro}

Strong vision-language models (VLMs) answer questions about camera motion between two views as if they read only one net image shift, a shortcut that benchmark accuracy hides. We show this for four VLMs, on left or right questions about a camera turn and a sideways translation, in two indoor datasets, where the ARKitScenes check covers three of the four VLMs. Such models are now trained and evaluated on how the camera moved \cite{yang2026mmsi,wang2026spatial}. A camera turn slides the whole image, and a camera translation slides near content more than far content. Both add up to one net image shift. When the camera turns toward the side it moves to, both motions slide the image the same way, so the side of the net shift answers both ``which way the camera turned'' and ``which side it moved to''. Separating the two causes of the shift is a classical problem of structure from motion \cite{24780}, and a model can skip this step. Neural networks often succeed through such a shortcut \cite{geirhos2020shortcut,mccoy2019right,sagawa2019distributionally}. Here the shortcut is the sum of the two correct features. Unlike shortcuts found in data, it follows from geometry: the camera poses and scene depth give the net shift for a given weighting of the content and tell on which pairs it fails, and the turn can be changed alone to test it. \cref{fig:overview} previews the three findings: a rendered turn against the translation defeats the VLMs (a), the motion with the larger share of the shift wins both questions (b), and a teacher that sees the answer still follows a wrong student (c).

\begin{figure*}[t]
\centering
\includegraphics[width=\textwidth]{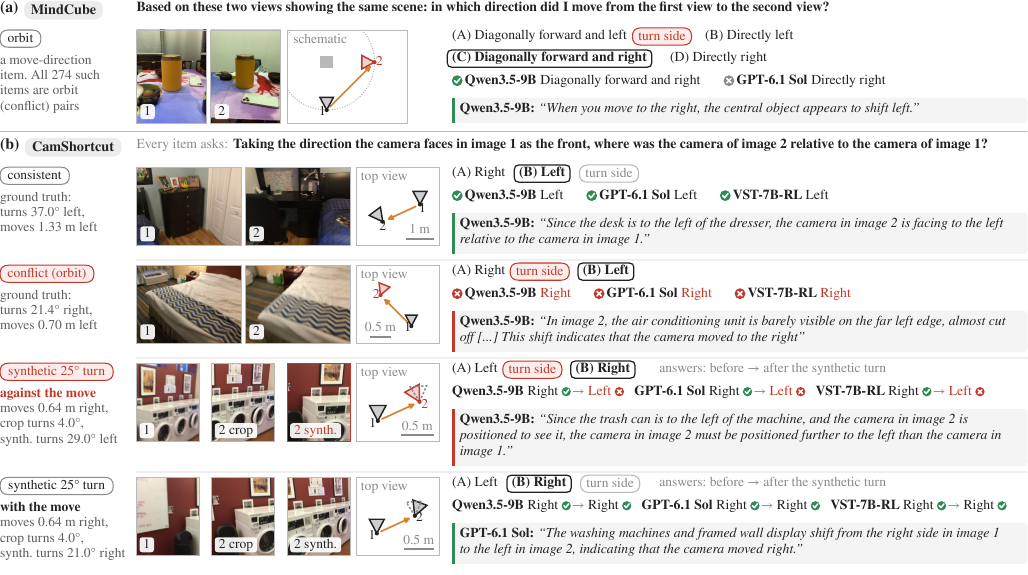}
\caption{A benchmark that does not label the case cannot see the shortcut. Real items, real model answers. (a) All 274 MindCube move items are conflict pairs (orbits). (b) \bench labels every ScanNet \cite{dai2017scannet} pair from ground-truth poses. The turn-side answer is correct on a consistent pair and wrong on a conflict pair, and a synthetic 25\textdegree{} turn against the translation flips all three models (Qwen3.5-9B, GPT-6.1 Sol and VST-7B-RL, a 7B VLM trained with RL on spatial questions). A box marks the ground-truth answer, and a ``turn side'' tag marks the option on the turn side, red where it is wrong. A green check marks a correct model answer, and a red cross marks a wrong answer that picks the turn side.}
\label{fig:examples}
\vspace{-2mm}
\end{figure*}

\vspace{1mm}
\emph{Benchmark accuracy hides the shortcut.} A camera benchmark scores whether the answer is correct and does not record whether the turn and the translation of an item agree, which decides whether the shortcut is correct on it. A pair is \emph{consistent} when the two motions go to the same side and \emph{conflict} when they go to opposite sides (\cref{fig:splits}a). \cref{fig:examples}a shows a move-direction item of MindCube. Like all such items, its two views circle a centered object, so the camera turns opposite to its step and every item is a conflict pair by construction. With no consistent pairs to compare against, a low score on them cannot be told apart from general weakness. The fair test is the \emph{consistent--conflict gap} (the gap), position accuracy on consistent pairs minus that on conflict pairs of the same turn and translation size.

\vspace{1mm}
\emph{Our benchmark exposes it.} \bench tests the predictions of a sign-rule model of two-view reasoning on pairs labeled from ground-truth poses. \cref{fig:examples}b shows how the label exposes the shortcut: the turn-side answer is right on a consistent pair and wrong on a conflict pair, and a synthetic turn against the translation flips it. All four strong open and frontier VLMs have a gap of at least 17.8 points (\cref{tab:main}). On rendered pairs that differ only in the turn, a turn \emph{against} the translation (toward the side opposite the camera's step) drives the position answers of all four VLMs below chance, and all four give both questions the same side on most such pairs (\cref{tab:render}). A learned pose network answers nearly every rendered pair, and people answer most real conflict pairs (\cref{tab:human}). Thinking does not remove the shortcut. It lifts only the consistent pairs of Qwen3.5-9B, where the net shift is correct, and thereby widens the gap. Its thoughts write the shortcut out as an argument, for example ``image 2 shows the right part of the scene, so camera 2 is on the right''.

\vspace{1mm}
\emph{Answer labels move the shortcut but do not remove it.} We fine-tune Qwen3.5-9B on answers alone (supervised fine-tuning, SFT) with three kinds of labels (\cref{sec:train}). (i) Pose labels on a \emph{designed pool} of ScanNet pairs, with as many conflict as consistent pairs at every turn and translation size, close most of the gap and fix most rendered against-turn pairs. They still leave most of the 24 \emph{hardest pairs} wrong, conflict pairs whose large net shift points away from the correct position, and do not raise accuracy on MindCube's four-option move items. (ii) Pose labels on a \emph{uniform sample} of ScanNet pairs, without this balancing, fix more of the hardest pairs only by leaning the other way, so consistent pairs fall below conflict pairs. (iii) MindCube's own training labels raise MindCube accuracy while the rendered failure stays. A benchmark's score can therefore rise while the shortcut stays.

\vspace{1mm}
\emph{Reinforcement learning and self-distillation keep the shortcut too.} GRPO~\cite{shao2024deepseekmath}, reinforcement learning (RL) that samples several answers per question and rewards the correct ones, leaves the shortcut in place at 48 updates on our RL pool when it starts from the base model, whose rewarded answers already use the shortcut. On-policy self-distillation (OPSD) \cite{zhao2026self} gives a finer signal than an answer reward. It gives the same model privileged information, such as the answer, and trains the student toward this privileged teacher on the student's own reasoning. From the same starting model, neither OPSD nor GRPO removes the shortcut in our runs. A second finding, \emph{teacher following}, concerns the teacher on the stock weights. At the token where a wrong student \emph{prefix}, the reasoning the student has already written, first names a side, the teacher given the answer still prefers that side on most prefixes, although its own continued answer mostly recovers (\cref{sec:train}, \cref{fig:overview}c).

\vspace{1mm}
Our contributions are:
\begin{itemize}
\vspace{1mm}
\item A sign-rule model of two-view camera reasoning that organises the tests into predictions (\cref{sec:theory}), and \bench, which labels every pair of ScanNet \cite{dai2017scannet} and ARKitScenes \cite{baruch2021arkitscenes} as consistent or conflict from ground-truth poses, matches the two cases in motion, and adds rendered and warped views that change only the turn (\cref{sec:bench}).
\vspace{-2mm}
\item Evidence that four strong VLMs answer as if they read only the net shift, with GPT-6.1 Sol partly separating the two motions, while a pose network does not and people lean on it less (\cref{sec:shortcut}).
\vspace{1mm}
\item A training study showing that answer labels and answer rewards move the shortcut without removing it (\cref{sec:train}).
\vspace{1mm}
\item \emph{Teacher following} in on-policy self-distillation: when the student first names a side and is wrong, the teacher still prefers it even with the answer (\cref{sec:teacher-follow}).
\end{itemize}

%% file: sec/2_related.tex
\section{Related Work}
\label{sec:related}

\vspace{-2mm}
\paragraph{Shortcut learning.}
Models often succeed through features that correlate with the label in the benchmark but not in general \cite{geirhos2020shortcut,mccoy2019right}. The usual tool is a test set in which the shortcut and the label disagree, built by curation or search \cite{mccoy2019right,sagawa2019distributionally,xiao2020noise}, and the usual fixes reweight groups \cite{liu2021just} or regularize explanations \cite{ross2017right}. In VLMs, answers that follow language priors are a shortcut of the same kind \cite{wu2022overcoming}. Unlike these, our shortcut follows from geometry, so the turn can be changed alone rather than found by curation (\cref{sec:supp-related}).

\vspace{-4mm}
\paragraph{Camera reasoning in VLMs.}
Multi-view spatial benchmarks ask how the camera moved or where one view lies relative to another \cite{wang2026spatial,yang2026mmsi,yeh2026seeing}, and spatial recipes add RL for spatial reasoning \cite{wang2026spatial,ouyang2025spacer,wu2026reinforcing}. Three works report that models confuse camera rotation with translation \cite{deng2026lost,tan2026natural,zhang2025dsi}. Where they combine the two motions in one item, the turn and the translation point to opposite sides, and no item has them agree (\cref{sec:supp-related}). \bench labels each item by whether the turn and the translation agree, matches the two cases in motion and changes the turn alone. This separates a model that adds the two motions into one shift from a model that simply estimates each motion poorly, since only the first fails mainly on conflict pairs and flips when only the turn changes. \emph{Why far looks up}~\cite{min2026far} finds a spatial shortcut in which a VLM uses image position or size as a proxy for depth. The shortcut here uses no proxy and instead adds two correct motion cues into one.

\vspace{-5mm}
\paragraph{RL and self-distillation.}
GRPO trains reasoning models from a verifiable answer reward \cite{shao2024deepseekmath}, and STaR filters rationales by the final answer \cite{zelikman2022star}. When correct and wrong rollouts use the same argument, an answer reward cannot separate them. On-policy self-distillation gives the same model privileged information and distills it into the student on the student's own rollouts \cite{zhao2026self}. Prior work finds that conditioning the teacher on the student's prefix can degrade its supervision in on-policy distillation~\cite{xu2026pass,zhu2026many}. We measure how often a teacher that holds privileged information follows a wrong prefix when the student commits to a side by a known shortcut.

%% file: sec/sec_theory.tex
\section{A Model of Two-View Camera Reasoning}
\label{sec:theory}

\subsection{What two views reveal}
\label{sec:theory-model}
\begin{figure}[t]
\centering
\includegraphics[width=\linewidth]{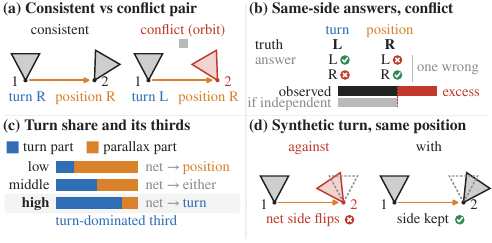}
\vspace{-2.0em}
\caption{On conflict pairs the net shift names only the side of the dominant motion. (a) Turn and position sides agree on consistent pairs and differ on conflict pairs. (b) On a conflict pair, two same-side answers include one wrong answer, and the excess is its share above independent answers. (c) In the turn-dominated third the net shift points to the turn side. (d) A synthetic turn against the translation flips the net-shift side. One with it keeps it.}
\label{fig:splits}
\end{figure}

A model sees two views of a static scene and answers a \emph{turn question} (did camera 2 turn left or right of camera 1) or a \emph{position question} (is camera 2 to the left or right of camera 1, in camera 1's frame). Camera 2 differs from camera 1 by a turn $\psi$ about the vertical axis and a sideways translation $t$, both counted positive to the right. The turn question asks for the turn side $\rho=\operatorname{sign}\psi$ and the position question for the position side $z=\operatorname{sign}t$. A pair is \emph{consistent} when $\rho=z$ and \emph{conflict} when $\rho\neq z$, as \cref{fig:splits}a illustrates. The typical conflict pair is an orbit. The direction of a static point that both cameras see moves to the left by the angle
\begin{equation}
A \,=\, \underbrace{\psi}_{\text{turn part}} \,+\, \underbrace{p}_{\text{parallax part}},
\qquad p=\arctan(t/Z)
\label{eq:theory-shift}
\end{equation}
for content on the optical axis at depth $Z$ (any turn size, \cref{sec:supp-theory-geometry}). The turn part is the same for every point. The parallax part has the side of the translation and shrinks with depth. With content at several depths, the difference between near and far slides gives the translation, and the slide extrapolated to far depth gives the turn.

\vspace{-3mm}
\paragraph{Two readers.}
A \emph{two-variable reader} separates the parts and answers each question from its own part at least as well as chance on pairs matched in motion, depth and content. A \emph{one-variable reader} keeps only the net shift
\begin{equation}
s \,=\, \psi + \bar p , \qquad \lambda \,=\, \frac{|\psi|}{|\psi| + |\bar p|},
\label{eq:theory-net}
\end{equation}
and answers both questions with the side of $s$. Here $\bar p$ is the mean parallax of the content the reader attends to, and the \emph{turn share} $\lambda$ is the turn's part of the summed magnitudes of the two components. Both readers are defined by their answers, not by whether the model writes a thought, and a measured model can sit between them.

\begin{proposition}[Sign rule]
\label{prop:theory-sign}
The side of the net shift is the turn side when $\lambda>\tfrac12$ and the position side when $\lambda<\tfrac12$. On a consistent pair it is both. On a conflict pair it is only the side of the motion that dominates (proof in \cref{sec:supp-theory-readers}).
\end{proposition}

\subsection{Predictions}
\label{sec:theory-pred}

The sign rule gives four predictions for a one-variable reader. 
\begin{itemize}
\item (P1) Position accuracy is at least as high on consistent as on conflict pairs of the same motion, while pure translation and pure rotation pairs are answered correctly. 
\item (P2) On a conflict pair the turn and position answers name the same side word, although the true sides always differ, which leaves them rarely both correct  (\cref{fig:splits}b). 
\item (P3) On conflict pairs, where $\lambda>\tfrac12$ the position question falls below chance, and where $\lambda<\tfrac12$ the turn question does. 
\item (P4) A turn about the camera center shifts every pixel independently of its depth, so a homography of image 2 can remove the turn or add a synthetic one while the camera position, and with it the position answer, stays fixed. A one-variable reader's position answer then follows the net shift: removing the turn moves it to the position side, a turn against the translation flips it once the turn's shift exceeds the parallax, and a turn with the translation leaves it unchanged (\cref{fig:splits}d).
\end{itemize}
A reader with two estimates that are both biased toward the same apparent motion gives the same answers, and we call a model a one-variable reader when it answers as one. The model organizes the tests below and is not tested against rival accounts. The turn share depends on how a reader weights content, and we approximate it by the \emph{measured turn share} $\omega$ from scene depth (\cref{sec:bench-metrics}).

%% file: sec/3_shortcut.tex
\section{The \bench Benchmark and Setup}
\label{sec:bench}

\begin{table}[t]
\centering
\scriptsize
\setlength{\tabcolsep}{3pt}
\caption{Four strong VLMs follow the net shift, and a pose network does not. Gap (consistent minus conflict position accuracy) and same-side excess in points, break rates in \%. $\downarrow$: lower is better, $\to\!0$: closer to zero is better. Same-side excess: share of conflict pairs whose two answers name one side, above that of independent answers. Against\,/\,With: break rates under a 25\textdegree{} synthetic turn. \legendbox{badbg}{Shaded}: about $3\times$ With.}
\label{tab:main}
\begin{tabular}{lcccc}
\toprule
& & & \multicolumn{2}{c}{Synthetic turn} \\
\cmidrule(lr){4-5}
Model & Gap $\to\!0$ & excess $\to\!0$ & Against $\downarrow$ & With $\downarrow$ \\
\midrule
Qwen3.5-9B     & 33.0 & $+16.6$ & \bc{66.0} & 24.5 \\
GLM-4.6V-Flash & 17.8 & $+18.2$ & \bc{48.7} & 15.1 \\
GPT-6.1 Terra  & 33.3 & $+7.6$  & \bc{64.1} & 21.8 \\
GPT-6.1 Sol    & 19.6 & $+5.5$  & \bc{50.8} & 18.1 \\
\midrule
\rowcolor{refbg} VGGT (pose network) & $-2.3$ & $-1.1$ & 0.8 & 8.2 \\
\bottomrule
\end{tabular}
\vspace{-3mm}
\end{table}

\begin{table}[t]
\vspace{2mm}
\centering
\scriptsize
\setlength{\tabcolsep}{3pt}
\caption{\bench at a glance. Every warped item has a same-crop control and appears in both option orders. cons.\,/\,confl.: consistent\,/\,conflict; tr.\,/\,rot.: pure translation\,/\,rotation.}
\label{tab:benchstats}
\begin{tabular}{@{}l l r@{\hspace{2pt}}l l@{}}
\toprule
Source & Strata & \multicolumn{2}{c}{Size} & Labels \\
\midrule
\multicolumn{5}{@{}l}{\textit{Real image pairs}} \\
\quad ScanNet held-out & cons.\,/\,confl.\,/\,tr.\,/\,rot. & 542 & pairs & GT poses \\
\quad ARKitScenes      & cons.\,/\,confl.\,/\,tr.        & 468 & pairs & GT poses \\
\quad MindCube move    & conflict (orbit)                & 274 & items & view layout \\
\addlinespace[2pt]
\multicolumn{5}{@{}l}{\textit{Turn-only views}} \\
\quad Warped             & synthetic or removed turn      & 228 & pairs  & homography \\
\quad Rendered, main set & turn with\,/\,against\,/\,none & 499 & bases  & render poses \\
\quad Rendered factorial & turn with\,/\,against\,/\,none & 15  & scenes & render poses \\
\bottomrule
\end{tabular}
\end{table}

\subsection{Construction}
\label{sec:bench-build}

\cref{tab:benchstats} summarizes the benchmark. Every pair is labeled from its ground-truth poses before any model sees it, as consistent or conflict. \emph{Pure translation} and \emph{pure rotation} pairs measure each motion alone. The ScanNet \cite{dai2017scannet} part holds 542 held-out pairs, 171 conflict and 171 consistent pairs matched in motion magnitude plus 100 pure translation and 100 pure rotation pairs, each asked forward and inverse. A second part repeats the construction on ARKitScenes \cite{baruch2021arkitscenes} with 468 pairs from 189 rooms. We also score the 274 move items of MindCube \cite{wang2026spatial}, four-option questions scored by exact option. Their views circle a centered object, so the camera always turns opposite to its step, and every item is a conflict pair by construction.

\vspace{-3mm}
\paragraph{Turn-only views.}
Two sets change only the orientation of camera 2 and keep its center, so the position answer stays fixed. \emph{Warped views} rotate a real image 2 with the homography $H = K R_{2'}^{\top} R_2 K^{-1}$, where $R_2$ and $R_{2'}$ are the original and new orientations of camera 2. The homography either removes the real turn of 164 turned pairs or adds a \emph{synthetic turn} of $25^\circ$, with or against the translation, to 64 pure translation pairs (228 pairs in all). The gold of every warped pair is re-derived from its new poses (\cref{sec:rd-bench}).

\label{sec:bench-render}
\emph{Rendered views} are drawn from ScanNet meshes and change the turn without warping a photograph. The main set holds 499 bases from 208 scenes. Each base renders camera 2 with a smaller turn with the translation and a larger turn against it, the larger turn chosen per base so that both views share the same fraction of the scene, since a turn against the translation keeps more of the view at the same angle. A smaller factorial on 15 scenes varies the size of the turn and of the sideways move (\cref{sec:supp-render}).

\subsection{Metrics}
\label{sec:bench-metrics}
Each metric below tests one prediction of the one-variable reader (\cref{sec:theory-pred}), marked P1 to P4.

\begin{itemize}
\item \emph{Consistent--conflict gap} (P1). The \emph{consistent--conflict gap}, or \emph{the gap}, is position accuracy on the 171 consistent pairs minus that on the 171 conflict pairs, which are matched in turn and translation size. A camera that turns toward the side it translates to looks away from what it saw, so about half of the consistent pairs share no visible content. These pairs are answered less accurately, which makes the gap conservative (\cref{sec:supp-full}).
\vspace{1mm}
\item \emph{Same-side share} and \emph{excess} (P2). The \emph{same-side share} is the share of conflict pairs on which the model's turn and position answers name the same side. Because the true turn and position sides of a conflict pair always differ, two such answers cannot both be correct, and exactly one of them is wrong. Two answers can also name the same side when each question separately follows the motion that dominates the image. The \emph{excess} is the same-side share minus the share expected if the two questions were answered independently, each with its own accuracy, within thirds of the sideways translation per degree of turn, a geometric proxy for the turn share. A positive excess means the two answers move together, as a one-variable reader predicts.
\vspace{1mm}
\item \emph{Measured turn share} $\omega$ (P3). The measured turn share approximates the turn share $\lambda$, which depends on the content a reader attends to. For pixels that both views see, each pixel's horizontal shift, from ground-truth depth and poses, is split into the part a pure rotation produces, with mean $\bar r$, and the remainder, which the translation produces, with mean $\bar t$, and $\omega=|\bar r|/(|\bar r|+|\bar t|)$. It weights every shared pixel equally, as a reader that attends to all shared content would. Real pure rotation and pure translation pairs give medians of 0.96 and 0.12.
\vspace{1mm}
\item \emph{Break rates} (P4). A synthetic turn changes the turn and leaves the position fixed. It breaks an answer when the same-crop control, cropped like the warped image but not turned, is answered correctly and the treated item wrong. \emph{Against} and \emph{With} are the break rates under a synthetic turn against and with the translation. A one-variable reader breaks under Against once the turn exceeds the parallax, and not under With.
\end{itemize}

On a conflict pair the net shift names the side of the stronger motion, so the shortcut answers one question correctly and the other wrongly (\cref{fig:splits}c). Of the 168 conflict pairs whose views share pixels, so that $\omega$ can be measured, the turn is stronger on 58.9\% (99 pairs). On these the shortcut fails the position question, and on the rest it fails the turn question. We therefore split the conflict pairs into thirds of $\omega$ (56 pairs each). The \emph{turn-dominated third} is the third with the highest $\omega$, and ``the turn dominates'' always refers to it.

\subsection{Experimental setup}
\label{sec:setup}

We evaluate four strong VLMs, Qwen3.5-9B and GLM-4.6V-Flash in thinking mode and GPT-6.1 Terra and Sol. Terra runs without reasoning on the real and warped image pairs and at low reasoning effort on the rendered pairs ( \cref{tab:supp-effort}). Sol runs at its default (low) effort unless we vary it (\cref{tab:supp-effort}). Open models decode greedily, and an unparsed answer counts as wrong. VGGT \cite{wang2025vggt}, a learned two-view pose network, answers from its predicted relative pose. It saw ScanNet but not ARKitScenes in training and serves as a reference.

\section{Strong VLMs Use the Net-Shift Shortcut}
\label{sec:shortcut}

\subsection{A gap on pairs matched in motion}
\label{sec:gap}\label{sec:matched}

\cref{tab:main} summarizes the shortcut measures for each model. On consistent and conflict pairs matched in turn and translation size, the four VLMs lose at least 17.8 points. Excluding the 91 consistent pairs that share no visible content widens the gap of Qwen3.5-9B from 33.0 to 42.3 points (\cref{sec:supp-full}).

\vspace{0mm}
Thinking raises the consistent accuracy of Qwen3.5-9B from 58.5\% with empty thought to 70.8\%, while its conflict accuracy stays near 38\%. Thinking thus helps only where the net shift is already correct, and grows the gap from 19.9 to 33.0 points.

\vspace{0mm}
The gap comes from comparing the two views, not from recalling the rooms. One image alone gives about chance accuracy, and mirrored images flip the answers of Qwen3.5-9B and both GPT-6.1 models at unchanged accuracy (\cref{sec:supp-full}).

\begin{figure}[t]
\centering
\includegraphics[width=\linewidth]{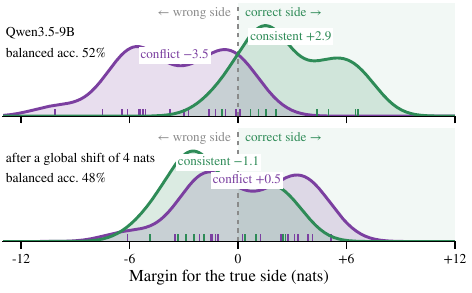}
\vspace{-1.5em}
\caption{No global correction of 4 nats removes the shortcut. Per-item margins of Qwen3.5-9B, the log-odds of the true over the wrong side word at the first side word of its thought, on 20 conflict and 10 consistent items (ticks; labels give the means). Bottom: every margin shifted by 4 nats against the net shift.}
\label{fig:flat}
\vspace{-3mm}
\end{figure}

\vspace{0mm}
\cref{fig:flat} shows why the gap is not a bias that a threshold can fix. At the first side word of its thought, Qwen3.5-9B puts most conflict items on the wrong side and most consistent items on the correct side, two distributions on either side of zero. Shifting every margin against the net shift moves conflict items across and pushes consistent items the other way, and balanced accuracy falls from 52\% to 48\%.

\subsection{The dominant motion wins both questions}
\label{sec:onevar}

\begin{figure}[t]
\centering
\includegraphics[width=0.95\linewidth]{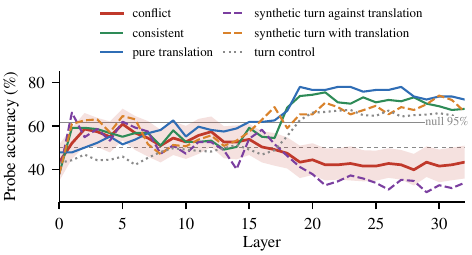}
\caption{A linear probe of the base model does not decode translation on conflict pairs. Probe accuracy for the translation side by Qwen3.5-9B layer and pair type. Band: 95\% interval on conflict pairs. Solid grey: 95th percentile of a permutation null. Dashed: chance. Turn control: the same probe trained for the turn side.}
\label{fig:probe}

\end{figure}

Qwen3.5-9B gives both questions the same side on 85.9\% of conflict pairs, and all four VLMs stay above the share expected from independent answers (\cref{tab:main}, excess). \cref{tab:measured} splits the conflict pairs into thirds of $\omega$. The motion with the larger share of the shift decides which question wins, as P3 predicts. On consistent pairs, sorted by translation per degree of turn, the two answers do not swap (\cref{sec:rd-tie}). Position accuracy falls across the thirds of $\omega$ and is below chance in the turn-dominated third for every model, where turn accuracy of Qwen3.5-9B reaches 95\% (\cref{fig:overview}b). The measured turn share predicts a turn-side pick on a position item with AUC 0.76 to 0.84 across the four VLMs (0.82 for Qwen3.5-9B, \cref{tab:measured}). A logistic fit of both answers on the rotation and translation parts of the image shift shows how closely each model ties the two questions to one estimate. Qwen3.5-9B and GPT-6.1 Terra are fit as well by one net-shift estimate shared by both questions, and GPT-6.1 Sol partly separates the two motions through its position answers (\cref{sec:rd-tie}). \Cref{fig:probe} looks inside the base model. A linear probe of its hidden state decodes the turn side, but at no layer the translation side of conflict pairs above the permutation baseline. In deep layers it follows the net shift instead: it is above the baseline on consistent and pure translation pairs and below chance on conflict pairs and under a synthetic turn against the translation.

\begin{table}[t]
\centering
\scriptsize
\setlength{\tabcolsep}{3.5pt}
\caption{The motion with the larger share of the shift wins both questions. Turn and position accuracy (\%) on conflict pairs split into thirds of the measured turn share $\omega$. \legendbox{badbg}{Shaded}: below chance. AUC: how well $\omega$ predicts a turn-side pick on a position item.}
\label{tab:measured}
\begin{tabular}{l ccc ccc c}
\toprule
& \multicolumn{3}{c}{Turn accuracy} & \multicolumn{3}{c}{Position accuracy} & \\
\cmidrule(lr){2-4}\cmidrule(lr){5-7}
Model & Low & Mid & High & Low & Mid & High & AUC \\
\midrule
Qwen3.5-9B     & \bc{21} & 59 & 95  & 66 & \bc{36} & \bc{9}  & 0.82 \\
GLM-4.6V-Flash & \bc{39} & 70 & 84  & 64 & \bc{25} & \bc{18} & 0.76 \\
GPT-6.1 Terra  & \bc{16} & 68 & 98  & 77 & \bc{41} & \bc{21} & 0.79 \\
GPT-6.1 Sol    & \bc{14} & 80 & 100 & 95 & 77      & \bc{32} & 0.84 \\
\bottomrule
\end{tabular}

\end{table}

\subsection{Changing only the turn moves the answer}
\label{sec:cf}
\emph{Rendered pairs.} On the 499 rendered bases (\cref{sec:bench-render}), position accuracy of Qwen3.5-9B is 93.9\% with a turn with the translation and 7.8\% with a larger turn against it at the same shared view ( \cref{tab:supp-scaled-render}). The other three VLMs fail the same way, while VGGT stays at 99.7\% or more (\cref{sec:supp-scaled-render}). At a fixed size, the failure comes from the direction of the turn: the same larger turn with the translation scores 64.3 points higher for Qwen3.5-9B.

\cref{tab:render} reports the smaller factorial: every VLM falls below chance on 35° against-turn pairs and gives both questions the same side on most of them. A larger turn makes the failure worse: position accuracy of Qwen3.5-9B falls from 45.8\% at 22\textdegree{} to 9.2\% at 35\textdegree{}, and GLM-4.6V-Flash behaves alike (\cref{sec:supp-render}). A larger translation does the opposite, as the net shift predicts. Under a 22\textdegree{} turn against the translation, a 0.4\,m move leaves the turn dominant, and Qwen3.5-9B answers the turn correctly on 90\% but the position on 8\%. A 1.0\,m move makes the translation dominant, and the two swap to 5\% and 85\%.

\begin{table}[t]
\centering
\scriptsize
\setlength{\tabcolsep}{3pt}
\caption{A rendered turn against the translation reverses the position answer of every VLM, on the 15-scene rendered factorial. Position accuracy with no turn and with a 35\textdegree{} turn with or against the translation (\%). Same side: share of both-parsed against-turn pairs whose two answers name one side (open models over the 22\textdegree{} and 35\textdegree{} pairs). \legendbox{badbg}{Shaded}: below chance. $^{\dagger}$35\textdegree{} pairs only, at low reasoning effort (\cref{tab:supp-effort}).}
\vspace{-1.0em}
\label{tab:render}
\begin{tabular}{lcccc}
\toprule
& \multicolumn{3}{c}{Position accuracy} & \\
\cmidrule(lr){2-4}
Model & No turn & With & Against & Same side \\
\midrule
Qwen3.5-9B                & 95.0  & 79.2 & \bc{9.2}  & 89.9 \\
GLM-4.6V-Flash            & 97.5  & 79.2 & \bc{8.3}  & 91.7 \\
GPT-6.1 Terra$^{\dagger}$ & 100.0 & 95.0 & \bc{15.0} & 90.0 \\
GPT-6.1 Sol$^{\dagger}$   & 100.0 & 86.7 & \bc{34.2} & 74.2 \\
\midrule
\rowcolor{refbg} VGGT (pose network) & 100.0 & 100.0 & 100.0 & 0.0 \\
\bottomrule
\end{tabular}
\vspace{-3mm}
\end{table}

\vspace{1mm}
\emph{Warped real frames.} On real pure translation pairs, a turn against the translation breaks 66.0\% of Qwen3.5-9B's correct answers, and a turn with the translation only 24.5\%. The other VLMs show the same asymmetry, and VGGT breaks at most 8.2\% (\cref{tab:main}). Image format does not explain these breaks: the warped image is resampled and the control is not, and a control resampled and re-encoded the same way gives break rates within 3 points.

On real turned pairs the warp can remove the turn of image 2. Only the translation remains and the net shift points to the correct position. For Qwen3.5-9B this lifts position accuracy on conflict pairs, where the turn misled it, about 24 points more than on consistent pairs, where the net shift was already right, as P4 predicts (\cref{tab:onevar}).

\subsection{People answer the conflict pairs}
\label{sec:human}

\Cref{tab:human} compares seven raters with Qwen3.5-9B. People answer pairs that defeat the models. They are right on 82.0\% of conflict pairs, against 37.7\% for Qwen3.5-9B, and a synthetic turn against the translation breaks 29\% of their correct answers, against 66.0\%. People thus lean on the shortcut less. They mark ``cannot tell'' on 39.6\% of consistent pairs, mostly where the two views share no content (\cref{sec:supp-human}). On answered items, accuracy is similar at 83.6\% on consistent and 84.3\% on conflict pairs.

\begin{table}[t]
\centering
\scriptsize
\setlength{\tabcolsep}{3pt}
\caption{People answer the conflict pairs that defeat the models. Seven raters (450 answers) on the two fixed 50-item sets, and Qwen3.5-9B on all benchmark items of each kind (\%). All: correct over all items. Answered: correct over items not marked ``cannot tell''. Break rate: share of correct same-crop controls answered wrongly under a 25° synthetic turn against the translation. \legendbox{badbg}{Shaded}: below chance.}
\label{tab:human}
\begin{tabular}{lcccc}
\toprule
& \multicolumn{3}{c}{People} & \\
\cmidrule(lr){2-4}
Item & All & \gr{Cannot tell} & Answered & Qwen3.5-9B \\
\midrule
Consistent pair             & 50.5 & \gr{39.6} & 83.6 & 70.8      \\
Conflict pair               & 82.0 & \gr{2.7}  & 84.3 & \bc{37.7} \\
Synthetic turn against      & 70.2 & \gr{2.6}  & 72.1 & \bc{37.9} \\
\midrule
Break rate, against $\downarrow$ & 29   & --        & --   & 66.0      \\
\bottomrule
\end{tabular}
\vspace{-3mm}
\end{table}

\subsection{A second dataset}
\label{sec:arkit}
On ARKitScenes, which VGGT never saw and still answers at 99\% or more, position accuracy again falls across the thirds of $\omega$ for Qwen3.5-9B, GPT-6.1 Sol and VST-7B-RL (\cref{tab:supp-arkit-tercile}). The synthetic-turn asymmetry replicates for Qwen3.5-9B and VST-7B-RL, is weaker for GPT-6.1 Sol and does not replicate for GLM-4.6V-Flash (\cref{tab:supp-arkit-ft}).

%% file: sec/5_training.tex
\section{What Answer-Only Training Fixes and What It Leaves}
\label{sec:train}

Answer labels and rewards move how far the model trusts the net shift. Training on labels that contradict the net shift could teach the model to read the two motions apart. Answer-only SFT without thinking on pose labels reduces the gap from 33.0 to 6.7 points, without raising accuracy on MindCube's four-option move items. MindCube labels leave the shortcut in place, as does GRPO from the base model at 48 updates on the RL pool, and OPSD from SFT with replay does not remove it either (\cref{tab:train}).

\begin{table*}[t]
\centering
\scriptsize
\setlength{\tabcolsep}{2.4pt}
\caption{Pose labels shrink the gap, but no training data we tested raises the hardest pairs without lowering the consistent pairs relative to SFT on the same pool. Accuracy and break rates (\%), gap in points, measures as in \cref{tab:main}. $\uparrow$/$\downarrow$: higher/lower is better, $\to 0$: closer to zero is better. \textbf{Bold}: best fix, \underline{underline}: second best; MindCube is not ranked. Hardest: correct answers of 24, threshold set after inspecting the data (\cref{sec:supp-moved-rootcause}). Rendered: 35° against-turn pairs of \cref{tab:render}. MindCube: exact accuracy on its 274 move items. Ranges span three runs of the designed pool, other values one run (\cref{tab:train-all}). $^\ddagger$Not external, since training holds the MindCube training split.}
\label{tab:train}
\begin{tabular}{llcccccccc}
\toprule
& & \multicolumn{3}{c}{ScanNet held-out} & & & \multicolumn{2}{c}{Synthetic turn} & \\
\cmidrule(lr){3-5}\cmidrule(lr){8-9}
Fix & Training data & Consistent$\uparrow$ & Conflict$\uparrow$ & Gap$\to\!0$ & Hardest$\uparrow$ & Rendered$\uparrow$ & Against$\downarrow$ & With$\downarrow$ & MindCube$\uparrow$ \\
\midrule
\rowcolor{refbg} None (Qwen3.5-9B) & -- & 70.8 & 37.7 & 33.0 & 4 & 9.2 & 66.0 & 24.5 & 43.8 \\
\midrule
SFT without thinking & designed pool & \best{91.2} & \second{84.5} & \best{6.7} & \second{8--11} & \second{85.8} & 41.9 & \second{8.7} & 19.3 \\
SFT without thinking & uniform sample & 76.0 & \best{90.1} & $-14.0$ & \best{18} & \best{91.7} & \best{16.6} & 24.2 & 19.7 \\
SFT without thinking & MindCube training split & 66.7 & 42.1 & 24.6 & 4 & 16.7 & 46.8 & 15.9 & 88.7$^{\ddagger}$ \\
SFT stating turn and translation & designed pool & 89.2 & 40.9 & 48.2 & 2 & 13.3 & 56.9 & \best{8.5} & 23.7 \\
SFT with replay, empty thoughts & designed pool, replay & 83.3 & 54.7 & 28.7 & 2 & 29.2 & 58.7 & 14.5 & 38.0 \\
\midrule
GRPO from the base model & RL pool, 48 updates & 72.2 & 32.5 & 39.8 & 1 & 10.0 & 73.5 & 26.2 & 34.7$^{\ddagger}$ \\
GRPO from SFT with replay & RL pool, 48 updates & \second{90.4} & 80.1 & \second{10.2} & 6 & 69.2 & \second{40.2} & 12.1 & 44.2$^{\ddagger}$ \\
OPSD from SFT with replay & RL pool, 48 updates & 89.5 & 71.3 & 18.1 & 3 & 55.8 & 45.7 & 9.4 & 37.2$^{\ddagger}$ \\
\bottomrule
\end{tabular}
\vspace{-3mm}
\end{table*}

\vspace{-3mm}
\paragraph{Setup.}
\label{sec:train-setup}\label{sec:train-results}
\cref{tab:train} lists the main arms, and \cref{tab:train-full} adds the natural-share control and the shift-balanced pool. All Qwen arms start from Qwen3.5-9B in thinking mode and train on ScanNet rooms disjoint from the held-out split, except four rooms that supply 18 replay and MindCube rows with no shared frame. They differ in the training data and the training signal. The \emph{designed pool} holds as many conflict as consistent pairs at every size of turn and sideways translation, so the turn side is the correct position on exactly half of the turned pairs. The \emph{uniform sample} takes its pairs and labels from the same candidates as the designed pool but draws them uniformly, with no balancing, turn range or per-room cap. The MindCube training split shares no item, group or image hash with MindCube's 274 move items. The supervised GLM-4.6V-Flash arms (\cref{sec:supp-glm-train}) start from GLM-4.6V-Flash.

\emph{SFT without thinking} trains on the answers alone, and \emph{SFT stating turn and translation} trains the model to state both motions before the answer. \emph{SFT with replay} also trains with empty thoughts but mixes in the base model's own outputs, thoughts included, so the trained model keeps thinking. GRPO~\cite{shao2024deepseekmath} rewards the final answer on an RL pool of ScanNet camera questions, MindCube training items and replay (\cref{sec:supp-train,sec:supp-moved-train}). The \emph{hardest pairs} are the 24 held-out conflict pairs whose net shift of at least 500 pixels points away from the correct position.

\vspace{-3mm}
\paragraph{Pose labels shrink the gap.}
\label{sec:train-sft}\label{sec:rootcause}\label{sec:train-cause}
SFT without thinking on the designed pool lifts conflict pairs of Qwen3.5-9B from 37.7\% to 84.5\%, consistent pairs rise as well, and rendered against-turn pairs rise from 9.2\% to 85.8\%.

The hardest pairs stay mostly wrong. SFT without thinking answers at most 11 of the 24 (\cref{tab:train}). Its remaining errors sit in the turn-dominated third (\cref{fig:pickratio}). The designed pool does not teach these pairs: in its largest-shift bin the net shift names the correct position on 500 of its 509 pairs, so following a large net shift is almost always rewarded, and the hardest pairs are exactly those where a large net shift is wrong. Supervising the decomposition does not help either: a model trained to state the turn and the translation first answers 2 of the 24 (\cref{tab:train-all}).

A uniform sample of ScanNet pairs lacks this pattern, since its net shift names the correct position on at most 65.2\% in every bin (\cref{sec:supp-train}). It lifts the hardest pairs to 18 of 24, but by over-correcting: its consistent pairs fall below its conflict pairs. On the pools we tested, no change to the training data raises the hardest pairs without lowering the consistent pairs relative to SFT on the same pool. An enlarged held-out set of 170 hard pairs from 74 rooms confirms this trade-off, although VGGT answers both kinds, so the data do not force it (\cref{sec:supp-train-results,tab:supp-enlarged}).

\vspace{-3mm}
\paragraph{MindCube labels raise MindCube with the shortcut intact.}
SFT on the MindCube training split reaches 88.7\% on MindCube's move items, all orbits, yet it still fails most rendered against-turn pairs and answers 4 of the 24 hardest pairs, as the base model does. Pose labels do not carry over in the other direction either (\cref{tab:train,sec:supp-uniform}).

\begin{figure*}[t]
\centering
\includegraphics[width=\textwidth]{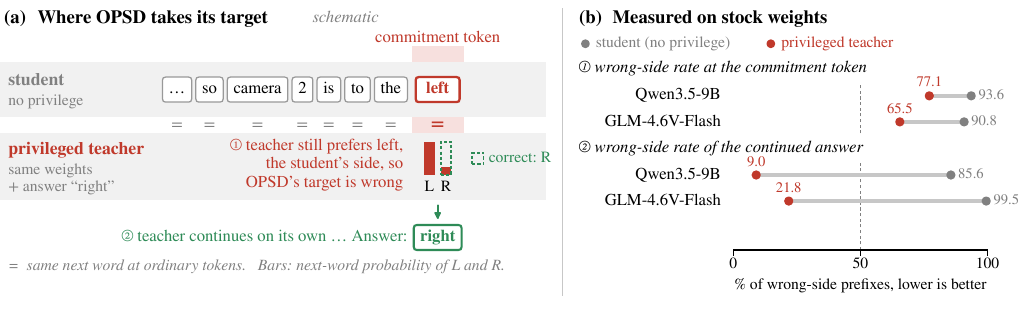}
\vspace{-2.5em}
\caption{The privileged teacher follows a wrong student at the commitment token, where OPSD takes its target, while its own continued answer mostly recovers. (a)~Schematic: the privileged teacher, reads the student's wrong-side prefix. (b)~Wrong-side rates on the stock weights, the share of wrong-side conflict prefixes on which each model names the student's side.}
\label{fig:teacher-following}
\end{figure*}

\paragraph{Answer rewards from the base model keep the shortcut.}
\label{sec:train-rl}
At 48 updates on this pool, GRPO from the base model retains the shortcut and the rendered failure, and its gap grows from 33.0 to 39.8 points (\cref{tab:train}). If the answers depend on the pair only through the net-shift side, the expected answer reward is highest at always copying that side whenever it is correct on more than half of each question's training items, which holds for the ScanNet part of our pool (\cref{prop:supp-onefeature} in the supplement). Starting instead from SFT with replay, which pose labels on the designed pool have already lifted to 54.7\% on conflict pairs, the same recipe lifts them to 80.1\% and rendered against-turn pairs from 29.2\% to 69.2\%. An answer reward can amplify correct conflict answers only once the model gives them.

\vspace{-3mm}
\paragraph{OPSD from SFT with replay keeps the shortcut.}
OPSD ~\cite{zhao2026self} gives the same model privileged information, here the correct answer or the pair with the turn removed, and trains the student token by token toward this privileged teacher on the student's own thoughts. Our run starts from SFT with replay, masks the loss at the thought's closing token and penalises an early close (\cref{sec:supp-lockin,tab:supp-recipes}). It does not remove the shortcut at 32 or 48 updates (\cref{tab:train}, \cref{tab:train-full}). Its learning rate is below GRPO's ($3\times10^{-7}$ against $10^{-6}$). These runs thus do not show which method is better.

\vspace{-3mm}
\paragraph{Teacher following.}
\label{sec:teacher-follow}
The privileged teacher tends to agree with the student exactly where the side is decided, which we call teacher following (\cref{fig:teacher-following}a). We measure it on the stock weights at the commitment token, the first word of the student's thought that names the side of camera~2, on wrong-side prefixes: student samples whose first position claim and final answer are both wrong, cut at that word. The wrong-side rate is the share of these prefixes on which the teacher names the student's side. With the correct answer as privilege, the wrong-side rate at the commitment token is 77.1\% for Qwen3.5-9B, against 93.6\% without privilege, and 65.5\% against 90.8\% for GLM-4.6V-Flash (\cref{fig:teacher-following}b).

Why does the teacher follow? Once the answer is given, the student's prefix holds no further evidence about the true side (\cref{prop:supp-screen}). But the teacher is a language model, and a prefix that has argued for a side makes that side the natural next word. Formally, the teacher's log-odds for the true side are a part fixed by its privileged information, including the answer, plus a part added by the student's prefix, $\ell^+(h)=\ell^+_0+\Lambda^+(h)$ (\cref{lem:supp-bayes}). The prefix part stays in the sum, so the teacher follows whenever the prefix pulls harder than the answer. The pull of a prefix, read as the preference of the same model without privilege, indeed separates the prefixes the teacher follows from those it resists (AUC 0.892 to 0.989 across both models and privileges). Following does not come from the shortcut. On consistent items, where a wrong-side prefix argues against the net shift, the teacher follows at least as often (81.2\% for Qwen3.5-9B, 67.9\% for GLM-4.6V-Flash).

The teacher's continued answer mostly recovers. When the teacher completes a wrong-side conflict prefix on its own, the final answer's wrong-side rate falls to 9.0\% (Qwen3.5-9B) and 21.8\% (GLM-4.6V-Flash) with the correct answer, against 85.6\% and 99.5\% without privilege (\cref{fig:teacher-following}b). We exclude continuations without an answer (\cref{sec:supp-teacher-follow}). With the de-rotated pair the rates are 52.0\% and 85.8\%. OPSD's per-token target thus sides with the prefix at the commitment token, and the teacher's answer recovers mainly when the privilege is the answer itself.

%% file: sec/7_lessons.tex
\section{Conclusion}
\label{sec:conclusion}\label{sec:discussion}
\vspace{-2mm}

Strong VLMs answer camera questions as if they read only the net image shift, a shortcut that benchmark accuracy hides and \bench exposes. All four VLMs lose at least 17.8 points when turn and translation conflict on motion-matched pairs, and the dominant motion wins both questions. A rendered turn against the translation drives every VLM below chance on position, and all four give both questions the same side on most such pairs. VGGT answers nearly every rendered pair, and people answer most real conflict pairs.

Answer-only training moves this shortcut without removing it. Balanced pose labels shrink the gap and fix most rendered against-turn pairs, yet leave most of the hardest conflict pairs wrong at the large shifts their data rarely contradict, without raising MindCube move accuracy. MindCube labels raise that score while the rendered failure stays, and GRPO and on-policy self-distillation keep the shortcut. Self-distillation also reveals \emph{teacher following}: where a wrong student first names a side, the privileged teacher still prefers that side on most prefixes because the written prefix outweighs the answer, and its continued answer recovers mainly when the privilege is the answer itself. The study covers a turn about the vertical axis plus a sideways translation, binary questions, indoor scenes and two datasets.

A correct camera answer does not show that a model reads camera motion. Camera benchmarks should also report the consistent--conflict gap, position accuracy where the turn dominates and the effect of changing only the turn. A model that reads camera motion answers conflict pairs as well as consistent ones and keeps its position answer when only the turn changes.
\label{sec:conclusion-end}

%% file: sec/9_llm_statement.tex
\section*{LLM Usage Statement}
Large language models were used as assistants in this work. They helped edit the text, write and debug analysis and plotting code, run and monitor experiments, and simulate reviewer feedback on drafts. The authors designed the study, checked every claim against the logged model outputs from which all reported numbers come, and found and verified all references. The vision-language models studied in the paper are objects of evaluation, not writing aids.

%% file: sec_analysis/supp_symbols_title.tex
\gdef\mcref#1{main~\cref{#1}}\gdef\Mcref#1{Main~\cref{#1}}
{\scriptsize\setlength{\tabcolsep}{4pt}
\refstepcounter{table}\label{tab:supp-symbols}
{\small Table~\thetable. Symbols and key terms, worded as in the main paper. Full definitions in \mcref{sec:theory,sec:bench,sec:train} and \cref{sec:supp-theory}.\par}\vspace{0.4em}
\begin{tabularx}{\textwidth}{@{}>{\raggedright\arraybackslash}p{0.2\textwidth}X@{}}
\toprule
Symbol or term & Meaning \\
\midrule
$\psi$, $t$ & Turn and sideways translation of camera 2, positive to the right \\
$\rho$, $z$ & Turn side $\operatorname{sign}\psi$ and position side $\operatorname{sign}t$ \\
$p$, $s$, $\sigma$ & Parallax, net shift $s=\psi+\bar p$ with $\bar p$ the mean parallax of the content the reader attends to, and the side of $s$ \\
$\omega$, $\lambda$ & Measured turn share $|\bar r|/(|\bar r|+|\bar t|)$ from ground-truth depth and poses, and the turn share $|\psi|/(|\psi|+|\bar p|)$ that it approximates \\
$H$, $K$, $R_2$, $R_{2'}$ & Turn-only homography, camera intrinsics, and orientation of camera 2 before and after the edit \\
$\mu$ & Share of conflict pairs on which the translation dominates \\
$D$, $G$ & Main rendered set: position accuracy With at the smaller turn $\psi_s$ minus Against at the larger turn $\psi_l$, and With minus Against at the same $\psi_l$ \\
$p_\theta$, $x$, $x^+$, $h$ & Model, student input, privileged input, and student prefix up to the commitment token \\
$\ell^+(h)$, $\ell^+_0$, $\Lambda^+(h)$ & Teacher's log-odds for the true side after $h$, its part fixed by the privileged input, and the part added by the prefix \\
\midrule
\multicolumn{2}{@{}l}{\emph{Pairs and measures}} \\
Consistent / conflict pair & Turn side equal to / different from position side \\
Pure translation / rotation & Turn below $5^\circ$ / translation below 0.10\,m \\
One- / two-variable reader & Answers both questions with the side of the net shift / answers each question from its own part, each at least at chance \\
Consistent--conflict gap & Position accuracy on consistent minus conflict pairs of the same turn and translation size; ``the gap'' \\
Translation per degree of turn & Sideways translation in m per degree of turn, $|t|/|\psi|$; a geometric proxy for the turn share, small where the turn dominates \\
Turn-dominated third & The third of conflict pairs with the highest $\omega$ (56 pairs) \\
Same-side share, excess & Share of conflict pairs whose two answers name one side, and its excess over the share expected from independent answers within thirds of translation per degree of turn \\
Turn-side pick & A position answer that names the turn side \\
Shared view & Smaller of the two fractions of pixels that reproject into the other image \\
Hardest pairs, enlarged set & 24 held-out conflict pairs whose net shift of ${\geq}500$\,px points away from the correct position, and 170 held-out hard pairs from 74 rooms \\
\midrule
\multicolumn{2}{@{}l}{\emph{Turn-only views}} \\
With / Against & A turn to the same side as the translation / to the opposite side. As column names, the break rate (warped views) or the position accuracy (rendered views) under such a turn \\
Warped views & Real image 2 re-oriented by $H$, with the turn removed (164 turned pairs, the de-rotated pairs) or a synthetic $25^\circ$ turn with or against the translation added (64 pure translation pairs) \\
Same-crop control, break & Image 2 cropped like the warped image but not turned. Break: control answered correctly, warped item wrong \\
Rendered views & Renders from ScanNet meshes: the main set of 499 bases ($\psi_s$ with and $\psi_l$ against the translation, at the same shared view) and the 15-scene factorial \\
\midrule
\multicolumn{2}{@{}l}{\emph{Training}} \\
Designed pool & As many conflict as consistent pairs at every size of turn and sideways translation \\
Uniform sample & The designed pool's candidates drawn uniformly, with no balancing, turn range or per-room cap \\
Shift-balanced / natural-share & Mined pairs with a net shift of ${\geq}500$\,px added until the net shift names the correct position on about half / pairs from the same videos at their original share \\
RL pool & ScanNet camera questions from the designed pool, MindCube training items and replay \\
SFT without thinking / with replay & Answer-only SFT with empty thoughts / the same, mixed with the base model's own outputs so that it keeps thinking \\
Privilege & The correct answer added to the prompt, or the de-rotated pair in place of image 2 \\
Commitment token, wrong-side prefix & First word of the student's thought that names the side of camera 2; a student sample whose first position claim and final answer are both wrong, cut there \\
Wrong-side rate & Share of wrong-side prefixes on which a model names the student's side \\
Teacher following & The privileged teacher prefers the student's side at the commitment token \\
\midrule
Differences & Positive: stronger shortcut (shortcut measures) or gain (training, privilege). Red bad, green good \\
\bottomrule
\end{tabularx}\par}

%% file: sec_analysis/supp_body.tex
\definecolor{diffbad}{HTML}{C0392B}
\definecolor{diffgood}{HTML}{2E8B57}

\setlength{\textfloatsep}{6pt plus 2pt minus 2pt}
\setlength{\dbltextfloatsep}{6pt plus 2pt minus 2pt}
\setlength{\floatsep}{4pt plus 2pt minus 2pt}
\captionsetup[table]{skip=3pt}
\section{Benchmark construction and protocol}
\label{sec:supp-bench}\label{sec:supp-moved}
\setcounter{table}{1}%

\subsection{Why current benchmarks miss the shortcut}
\label{sec:supp-related}\label{sec:bench-why}

Prior tests of rotation--translation confusion \cite{deng2026lost,tan2026natural,zhang2025dsi} hold no item on which the two motions agree: VRRPI-Bench pairs every lateral translation with an opposite yaw and names both motions in each option, \cite{tan2026natural,zhang2025dsi} score the combination as one arc or orbit label, and MindCube's move items are all orbits (\mcref{fig:examples}a). Unlike shortcuts exposed by curated test sets \cite{geirhos2020shortcut,mccoy2019right,sagawa2019distributionally}, this one sums the two correct features, so the turn can be changed alone.

\subsection{Pairs, labels and scoring}
\label{sec:rd-bench}\label{sec:theory-design}

\paragraph{ScanNet pairs.} Held-out rooms are disjoint from the training pools and external sets except four rooms, which supply 18 replay and MindCube rows with no shared frame. The position side is the sign of the lateral part of $R_1^\top(c_2-c_1)$, the turn side that of the yaw; turned pairs turn $15^\circ$ to $90^\circ$, move $\geq$0.3\,m and share an annotated object, and any stored label that disagrees is refused. Pairs are asked forward, inverse (kept where the lateral side flips) and, if turned, about the turn.

\paragraph{Warped views.} $H$ with $R_{2'}=R_1$ removes the turn of 164 pairs; a $25^\circ$ turn is added to 64 pure translation pairs. Both images are cropped to the largest valid rectangle, shared by the same-crop control, gold is re-derived from the new poses, and items appear in both option orders (a \emph{unit} is a base pair, question and order).

\paragraph{Further measures.} \emph{Twin}: share of units right under both synthetic turns. \emph{Conflict-specific repair}: de-rotation gain on matched conflict minus consistent pairs. The excess uses each model's own accuracies within thirds of translation per degree of turn.

\paragraph{Scoring.} A cut at the length cap is wrong. A missing \texttt{<answer>} option is wrong, except that VST-7B-RL, its base and SpaceR-7B are read for one named option (\cref{tab:supp-recipes}); intervals resample rooms. Lists, labels, crops, homographies and the scorer are released, and images are rebuilt from ScanNet~\cite{dai2017scannet}.

\subsection{Human study}
\label{sec:supp-human}\label{sec:rd-people}\label{tab:supp-people}

Two fixed sets of 50 items mix 25 consistent and 25 conflict position items with 25 pure translation pairs, each shown as a same-crop control and, 25 items later, with a synthetic turn against the translation. Seven raters (450 answers) chose left, right or ``cannot tell''. On the 23 conflict items nobody marked ``cannot tell'', people are right on 83.8\% and Qwen3.5-9B on 26.1\% ([$+33.7$, $+79.6$] points); 12 of the 13 items most raters could not tell share no view.

\section{Additional results on the shortcut}
\label{sec:supp-mech}

\subsection{Gaps by model. Label and view checks}
\label{sec:supp-moved-matched}\label{sec:supp-full}\label{sec:supp-extra}\label{tab:alt}\label{tab:overlap}\label{tab:supp-full}

\begin{table}[t]
\centering
\scriptsize
\setlength{\tabcolsep}{2.4pt}
\caption{Strong VLMs read each motion alone but fail conflict pairs; more reasoning narrows the gap of GPT-6.1 Sol without closing it; weak VLMs sit near chance on position; VGGT answers nearly every item. Accuracy (\%), gap in points. Conflict and synthetic cells: \legendbox{badbg}{Red} below chance, \legendbox{goodbg}{Green} above.}
\label{tab:leaderboard}
\begin{tabular*}{\linewidth}{@{\extracolsep{\fill}}lccccccc@{}}
\toprule
& \multicolumn{2}{c}{Alone} & \multicolumn{2}{c}{Combined} & & & \\
\cmidrule(lr){2-3}\cmidrule(lr){4-5}
Model & Transl. & Rot. & Cons. & Confl. & MindCube & \shortstack{Synth.\\against} & Gap \\
\midrule
Qwen3.5-9B & 81.5 & 89.0 & 70.8 & \bc{37.7} & 43.8 & \bc{37.9} & \textcolor{diffbad}{33.0} \\
\quad no thought & 76.5 & 91.0 & 58.5 & \bc{38.6} & 33.6 & \bc{40.2} & \textcolor{diffbad}{19.9} \\
GLM-4.6V-Flash & 68.0 & 81.0 & 56.7 & \bc{38.9} & 43.1 & \bc{43.0} & \textcolor{diffbad}{17.8} \\
\quad no thought & 65.5 & 77.0 & 57.3 & \bc{41.5} & 39.8 & \bc{45.7} & \textcolor{diffbad}{15.8} \\
GPT-6.1 Terra & 86.0 & 98.0 & 78.4 & \bc{45.0} & 45.6 & \bc{35.9} & \textcolor{diffbad}{33.3} \\
GPT-6.1 Sol, low & 95.0 & 96.0 & 86.3 & \gc{66.7} & 63.5 & \bc{49.2} & \textcolor{diffbad}{19.6} \\
\quad medium & 95.5 & 95.0 & 84.2 & \gc{68.1} & 67.9 & \gc{50.4} & \textcolor{diffbad}{16.1} \\
\quad high & 96.5 & 96.0 & 85.4 & \gc{72.2} & 74.8 & \gc{57.8} & \textcolor{diffbad}{13.2} \\
\midrule
Qwen2.5-VL-7B & 53.5 & 66.0 & 55.3 & \bc{48.5} & 36.1 & \gc{55.9} & \textcolor{diffbad}{6.7} \\
VST-7B-RL & 93.0 & 94.0 & 89.5 & \bc{33.9} & 32.5 & \bc{36.7} & \textcolor{diffbad}{55.6} \\
Qwen2.5-VL-3B & 50.5 & 62.0 & 47.1 & 51.2 & 40.9 & 50.4 & \textcolor{diffgood}{$-4.1$} \\
MindCube-RL 3B & 52.0 & 68.0 & 48.5 & 51.8 & 33.2 & 50.4 & \textcolor{diffgood}{$-3.2$} \\
SpaceR-7B & 55.5 & 67.0 & 49.7 & 47.4 & 39.8 & 60.2 & \textcolor{diffbad}{2.3} \\
\midrule
VGGT & 99.5 & 100.0 & 97.1 & \gc{99.4} & n.a. & \gc{99.2} & \textcolor{diffgood}{$-2.3$} \\
\bottomrule
\end{tabular*}
\par\vspace{2pt}
{\raggedright\scriptsize Transl. / Rot.: pure translation / rotation. Cons. / Confl.: ScanNet position on consistent / conflict pairs. MindCube: its 274 move items, exact option (VST-7B-RL leaves 19\% unparsed). Synth. against: accuracy under a synthetic turn against the translation. VST-7B-RL is RL-trained from Qwen2.5-VL-7B \cite{yang2026visual}.\par}
\end{table}

\paragraph{The gap is conservative.} Consistent pairs share less view than conflict pairs (median 0.00 against 0.27, AUC 0.93) at a similar depth spread (AUC 0.49), and dropping the 91 consistent pairs with no shared view widens the gap of Qwen3.5-9B from 33.0 to 42.3 points (paired [$+3$, $+16$]).

\paragraph{Checks.} The answer rule on ground-truth poses recovers every gold. One image alone gives about chance, and mirroring both images flips the answers of Qwen3.5-9B, two of its trained versions and both GPT-6.1 models at unchanged accuracy, so they compare the views rather than recall rooms. For Qwen3.5-9B, accuracy by gold side (42 / 34\%) and by thought length (37 / 39 / 39\%) and a rarely followed corrected first clause (8 to 17\%) rule out a side prior, drift and a defended early claim.

\subsection{One side for both. The larger share wins}
\label{sec:rd-tie}\label{sec:rd-pred}

\begin{table}[t]
\centering
\scriptsize
\setlength{\tabcolsep}{2.5pt}
\caption{Shortcut measures beyond \mcref{tab:main}. %
 Same side in \%, Twin in \% of units, weakest end in \%, excess and repair in points; positive favours the shortcut. \legendbox{badbg}{Red}: same side above one half or weakest end below chance. \legendbox{goodbg}{Green}: VGGT.}
\label{tab:onevar}\label{tab:xmodel}
\begin{tabular*}{\linewidth}{@{\extracolsep{\fill}}lccccc@{}}
\toprule
Model & \shortstack{Same\\side} & \shortstack{Excess,\\$\omega$ bins} & Twin & \shortstack{Weakest end,\\position / turn} & \shortstack{Conflict-\\specific repair} \\
\midrule
Qwen3.5-9B & \bc{85.9} & \textcolor{diffbad}{$+14.2$} & 28.9 & \bc{9 / 21} & \textcolor{diffbad}{$+24$} \\
\quad no thought & \bc{80.1} & \textcolor{diffbad}{$+15.9$} & -- & -- & -- \\
GLM-4.6V-Flash & \bc{77.8} & \textcolor{diffbad}{$+14.4$} & 37.5 & \bc{18 / 39} & \textcolor{diffbad}{$+1$} \\
GPT-6.1 Terra & \bc{74.3} & \textcolor{diffbad}{$+5.3$} & 27.0 & \bc{21 / 16} & \textcolor{diffbad}{$+20$} \\
GPT-6.1 Sol & \bc{64.9} & \textcolor{diffbad}{$+3.6$} & 41.8 & \bc{32 / 14} & \textcolor{diffbad}{$+12$} \\
\quad medium effort & -- & -- & 38.3 & \bc{36 / 13} & \textcolor{diffbad}{$+16$} \\
\quad high effort & -- & -- & 45.3 & \bc{39 / 20} & \textcolor{diffgood}{$-3$} \\
VST-7B-RL & -- & -- & 26.7 & \bc{2 / 21} & \textcolor{diffbad}{$+21$} \\
VGGT & -- & -- & \gc{89} & n.a. & n.a. \\
\bottomrule
\end{tabular*}
\par\vspace{2pt}
{\raggedright\scriptsize Excess intervals: Qwen3.5-9B [9, 18], Terra [0, 10], Sol [0, 7]. Weakest end: position in the turn-dominated third / turn in the lowest third of $\omega$. --: not run.\par}
\end{table}

\paragraph{The tie.} Every VLM names one side on over half the conflict pairs, above the independent-error bound for two-variable readers (\cref{prop:supp-pred2}). With $\omega$ bins both GPT-6.1 excess intervals reach zero. GPT-6.1 Sol answers the turn on 80.4\% and the position on 76.8\% of the middle third. Thus the evidence for Sol is the turn-only test (\cref{tab:supp-scaled-render}). Against / With is 49.8 / 22.1 and 43.7 / 20.7\% for Sol at medium and high effort and 68.9 / 11.7\% for VST-7B-RL.

\paragraph{One shared estimate or two.} A logistic fit of each answer on the rotation and translation parts of the mean shift gives the weight $w$ on rotation, 0.5 for a net-shift reader. Qwen3.5-9B ($w=0.53$ for turn, 0.54 for position) and GPT-6.1 Terra (0.53, 0.49) fit as well with one shared weight ($\Delta$AIC $+5.3$ [$-2.9$, $+23.3$], $+1.1$ [$-3.3$, $+13.7$]); GPT-6.1 Sol separates partly through the position question (0.53, 0.41; $\Delta$AIC $+28.7$ [$+12.8$, $+56.3$]).

\paragraph{The swap.} By thirds of translation per degree of turn, Qwen3.5-9B's conflict position answers rise (12.3, 31.6, 70.2\%) as its turn answers fall (94.7, 59.6, 19.3\%), while its consistent answers do not swap (position 84.2, 73.7, 73.7\%). The crossover in $\omega$ also holds on the 48 conflict pairs with little forward motion, pitch and roll.

\subsection{The turn alone shifts the position answer}
\label{sec:supp-moved-cf}\label{sec:supp-render}\label{sec:supp-scaled-render}\label{tab:dose}\label{tab:supp-render-controls}

\paragraph{Warped views.} Against $-$ With shrinks as the move, and with it the parallax, grows: by thirds of the move from 70 to 45 to $-2$ points for Qwen3.5-9B, while people break 44, 17 and 7\%. A control resampled and re-encoded like the warped image moves the break rates by at most 3 points.

\paragraph{Rendered views.} Renders use vertex-coloured ScanNet meshes, yaw only, holes up to 15\% inpainted. In the 15-scene factorial (moves of 0.4 to 1.0\,m, turns of $22^\circ$ and $35^\circ$), position accuracy against the translation falls from 45.8 to 9.2\% for Qwen3.5-9B and from 40.0 to 8.3\% for GLM-4.6V-Flash as the turn grows, and stays at 79 to 88\% with it. In the main set $\psi_l$ is solved per base so that both directions share the same view (within 0.03); the cells, $D$, $G$ and the verdict rule were registered in advance, and the verdict is PASS for all four VLMs.

\begin{table}[t]
\centering
\scriptsize
\setlength{\tabcolsep}{2.6pt}
\caption{Every VLM fails the larger turn against the translation at the same shared view, and VGGT does not. Main rendered set, position accuracy (\%). \legendbox{badbg}{Red}: below chance. \legendbox{goodbg}{Green}: above.}
\label{tab:supp-scaled-render}
\resizebox{\linewidth}{!}{%
\begin{tabular}{@{}lcccccc@{}}
\toprule
& & & & & \multicolumn{2}{c}{Differences (points)} \\
\cmidrule(l){6-7}
Model & Bases & No turn & With, $\psi_s$ & Against, $\psi_l$ & $D$ [95\% interval over scenes] & $G$ \\
\midrule
Qwen3.5-9B & 499 & 94.7 & 93.9 & \bc{7.8} & \textcolor{diffbad}{$+86.1$ [$+83$, $+89$]} & \textcolor{diffbad}{$+64.3$} \\
GLM-4.6V-Flash & 499 & 86.9 & 86.4 & \bc{20.0} & \textcolor{diffbad}{$+66.3$ [$+64$, $+69$]} & \textcolor{diffbad}{$+46.6$} \\
GPT-6.1 Sol & 208 & 99.0 & 98.6 & \bc{12.7} & \textcolor{diffbad}{$+85.8$ [$+81$, $+90$]} & \textcolor{diffbad}{$+68.0$} \\
GPT-6.1 Terra & 208 & 99.8 & 99.8 & \bc{3.6} & \textcolor{diffbad}{$+96.2$ [$+94$, $+98$]} & \textcolor{diffbad}{$+79.6$} \\
VGGT & 499 & 100.0 & 100.0 & \gc{99.7} & $+0.3$ & \textcolor{diffgood}{$-3.2$} \\
\bottomrule
\end{tabular}}
\end{table}

\paragraph{Checks.} Two paraphrases and a hint that turns shift near and far content alike leave Against at 1 to 18\% for both open models. On parsed answers alone, $D=+86.6$ for Qwen3.5-9B and all below-chance cells stay below chance.

\subsection{Linear probe and ARKitScenes}
\label{sec:probe}\label{sec:supp-arkit}\label{sec:rd-arkit}\label{tab:supp-arkit-lb}

\paragraph{Probe.} A logistic probe on 32 principal components of each of the 33 layers, read after \texttt{Turn:} or \texttt{Camera 2:} and trained with room-grouped folds in which the two sides are uncorrelated, never decodes the translation side of conflict pairs above a max-over-layers permutation null; a turn probe reaches 0.67 to 0.70.

\paragraph{ARKitScenes.} The builder is ported unchanged (468 pairs, 189 rooms). Rooms are closer (median depth 1.2 against 1.6 to 1.8\,m), so the image shift opposes the translation on 33.1\% of conflict pairs against 58.9\% on ScanNet; gaps are not compared across datasets. Under ARKitScenes' own cut points the crossover reappears (Qwen3.5-9B position 86.8, 59.6, 32.7\%).

\begin{table}[t]
\centering
\scriptsize
\setlength{\tabcolsep}{2.2pt}
\caption{ARKitScenes: position accuracy falls across the thirds of $\omega$ (ScanNet cut points, 80 / 62 / 15 pairs), and two VLMs break far more under a turn against the translation. Gap in points, accuracy and breaks in \%. \legendbox{badbg}{Red}: below chance, or Against above With with interval excluding 0.}
\label{tab:supp-arkit-tercile}\label{tab:supp-arkit-ft}
\begin{tabular*}{\linewidth}{@{\extracolsep{\fill}}lcccccc@{}}
\toprule
& & \multicolumn{3}{c}{Position by $\omega$ third} & \multicolumn{2}{c}{Synthetic turn} \\
\cmidrule(lr){3-5}\cmidrule(l){6-7}
Model & Gap & Low & Mid & High & Against & With \\
\midrule
Qwen3.5-9B & \textcolor{diffbad}{21.9} & 82.5 & \bcx{40.3} & \bcx{20.0} & \bcx{43.8} & 19.2 \\
GLM-4.6V-Flash & \textcolor{diffbad}{7.0} & 81.2 & \bcx{41.9} & \bcx{46.7} & 28.1 & 22.3 \\
VST-7B-RL & \textcolor{diffbad}{28.4} & 86 & \bcx{29} & \bcx{7} & \bcx{48.3} & 16.8 \\
GPT-6.1 Sol (low) & \textcolor{diffbad}{9.1} & 97.5 & 80.6 & \bcx{46.7} & 20.5 & 9.2 \\
VGGT & $-0.6$ & \gcx{100.0} & \gcx{100.0} & \gcx{100.0} & \gcx{1.9} & 0.9 \\
\bottomrule
\end{tabular*}
\end{table}

\section{Training study}
\label{sec:supp-threads}

\subsection{Pools and recipes}
\label{sec:supp-train}\label{sec:supp-setup}\label{sec:supp-eval}\label{sec:supp-moved-train}\label{sec:supp-teacher}\label{sec:supp-lockin}\label{sec:lockin}\label{sec:train-criterion}

\begin{table}[t]
\centering
\scriptsize
\setlength{\tabcolsep}{3pt}
\caption{Training and evaluation settings. All RL arms share one recipe and differ in initial weights and training signal.}
\label{tab:supp-recipes}\label{tab:supp-effort}
\begin{tabular*}{\linewidth}{@{\extracolsep{\fill}}p{0.17\linewidth}p{0.79\linewidth}@{}}
\toprule
RL (both) & Adafactor, bfloat16, gradient clip 1.0, no reference-policy KL penalty; 32 questions $\times$ 8 rollouts (12 ScanNet, 12 MindCube, 8 replay); 48 updates, read at 16 and 32; temperature 1.0, 32{,}768-token cap \\
GRPO & learning rate $10^{-6}$ after a four-update warmup; reward 1.2 if correct, 0.2 if wrong, 0 unless the thought is closed and $\geq$100 tokens \\
OPSD & learning rate $3\times10^{-7}$; forward KL over the full vocabulary to the frozen privileged teacher, no per-entry clip, masked at the thought's closing token, early close penalised \\
SFT & 5,320 answer-only camera rows (+2,660 replay rows for SFT with replay); LoRA rank 16, $\alpha=32$, on the language projections, vision merger and last four vision blocks; AdamW $10^{-4}$, cosine, 5\% warmup, batch 32, three epochs \\
Open models & vLLM, bfloat16, greedy, $\leq$32,768 new tokens: Qwen/Qwen3.5-9B, zai-org/GLM-4.6V-Flash, rayruiyang/VST-7B-RL, RUBBISHLIKE/SpaceR, Qwen/Qwen2.5-VL-7B- and -3B-Instruct, MLL-Lab/MindCube-RL-PlainCogMap-FromSFT, facebook/VGGT-1B (camera head) \\
GPT-6.1 & Codex command line, tools and web search off; Sol at low effort (also medium, high); Terra without reasoning on real, warped and mirrored pairs, at low effort on rendered views \\
Parsing & VST-7B-RL, its base and SpaceR-7B ignore the answer tags and are read for one named option \\
VGGT & no intrinsics; position right iff $(-R^\top T)_x>0$, turn left iff $(R^\top e_z)_x<0$, with $[R\,|\,T]$ the extrinsic of frame 2; trained on ScanNet, a reference only \\
\bottomrule
\end{tabular*}
\end{table}

\paragraph{Pools.} All Qwen arms start from Qwen3.5-9B in thinking mode on rooms disjoint from the held-out split, except four that supply 18 replay and MindCube rows with no shared frame. The supervised GLM-4.6V-Flash arms (\cref{sec:supp-glm-train}) start from GLM-4.6V-Flash. The designed pool (2,082 pairs; turns $20^\circ$ to $55^\circ$) balances the two kinds of pair but not the net shift, which names the correct position on 51.0, 67.8, 75.8 and 98.2\% of its pairs below 250, to 500, to 721 and from 721\,px, against 56.7, 61.8, 58.0 and 65.2\% in the uniform sample. The shift-balanced pool adds mined pairs from 500\,px; its natural-share control has 505 mined rows against 1,123. The RL pool is 37.5\% ScanNet, 37.5\% MindCube and 25\% replay.

\paragraph{Recipes.} The OPSD teacher is SFT with replay, frozen and given the ground-truth answer in the official OPSD prompt \cite{zhao2026self}. Without the early-close term, OPSD at GRPO's learning rate collapsed into empty thoughts within 2 to 7 updates; the stable recipe adds the term at a lower learning rate, so OPSD and GRPO are compared at equal updates only. Over three seeds the gap is $6.0\pm0.6$ for SFT without thinking, $28.8\pm3.1$ for SFT with replay, $39.4\pm2.4$ for GRPO from the base model, $10.9\pm2.8$ for GRPO and $19.6\pm1.6$ for OPSD from SFT with replay (48 updates); differences below 5 points are not interpreted.

\subsection{What each fix moves and what it leaves}
\label{sec:supp-train-results}\label{sec:supp-enlarged}\label{sec:supp-decomp}\label{sec:supp-causes}\label{sec:supp-uniform}\label{sec:supp-mindcube-format}\label{sec:supp-moved-rootcause}\label{sec:supp-glm-train}\label{sec:supp-rebalance}\label{sec:supp-moved-discussion}\label{tab:supp-arkit-post}\label{tab:supp-smallcell}\label{tab:supp-render-trained}\label{tab:supp-glm}\label{tab:train-diag}\label{fig:pickratio}\label{fig:rootcause}

\begin{table*}[t]
\centering
\scriptsize
\setlength{\tabcolsep}{1.6pt}
\caption{Every arm of the training study: the arms of \mcref{tab:train}, two further pools and the GRPO and OPSD checkpoints. Pools rich in large-shift counter-examples (shift-balanced, uniform) lift the hardest pairs at the cost of consistent pairs, and the arms that close the gap do so with a shorter thought or lower All-Angles accuracy. Accuracy and breaks in \%, gap in points. \legendbox{badbg}{Red} below chance, \legendbox{goodbg}{Green} above.}
\label{tab:train-all}\label{tab:train-full}\label{tab:supp-enlarged}\label{tab:supp-seeds}
\begin{tabular}{@{}llc cc cc c cc cc c c@{}}
\toprule
& & & \multicolumn{2}{c}{ScanNet held-out} & \multicolumn{2}{c}{Hard pairs} & & \multicolumn{2}{c}{Synthetic turn} & \multicolumn{2}{c}{External} & & \\
\cmidrule(lr){4-5}\cmidrule(lr){6-7}\cmidrule(lr){9-10}\cmidrule(lr){11-12}
Fix & Training data & Runs & Consistent & Conflict & \shortstack{Hardest\\(of 24)} & \shortstack{Enlarged\\(340 items)} & \shortstack{Rendered,\\$35^\circ$ against} & Against & With & \shortstack{MindCube\\move} & All-Angles & \shortstack{Median\\tokens} & \shortstack{Gap\\(points)} \\
\midrule
None (Qwen3.5-9B) & -- & 1 & 70.8 & \bc{37.7} & \bc{4} & \bc{11.8} & \bc{9.2} & 66.0 & 24.5 & 43.8 & 64.1 & 2687 & \textcolor{diffbad}{33.0} \\
\midrule
SFT without thinking & designed pool & 3 & 91.2 & \gc{84.5} & \bc{8--11} & \bc{31.5--40.3} & \gc{85.8} & 41.9 & 8.7 & 19.3 & 45.9 & 8 & \textcolor{diffbad}{6.7} \\
SFT without thinking & natural-share control & 3 & 88.9 & \gc{84.8} & \bc{7--9} & \bc{35.9--39.7} & \gc{88.3} & 33.0 & 14.6 & 26.3 & -- & -- & \textcolor{diffbad}{4.1} \\
SFT without thinking & shift-balanced pool & 4 & 74.6 & \gc{88.6} & 12--16 & 47.9--63.5 & \gc{83.3--87.5} & 36.6 & 27.5 & 23.7 & -- & -- & \textcolor{diffgood}{$-14.0$} \\
SFT without thinking & uniform sample & 3 & 76.0 & \gc{90.1} & \gc{17--18} & \gc{67.6} & \gc{91.7--100} & 16.6 & 24.2 & 19.7 & -- & -- & \textcolor{diffgood}{$-14.0$} \\
SFT without thinking & MindCube training split & 3 & 66.7 & \bc{42.1} & \bc{4--8} & -- & \bc{15.0--20.8} & 46.8 & 15.9 & 88.7$^{\ddagger}$ & -- & -- & \textcolor{diffbad}{24.6} \\
SFT stating turn and translation & designed pool & 1 & 89.2 & \bc{40.9} & \bc{2} & \bc{10.6} & \bc{13.3} & 56.9 & 8.5 & 23.7 & -- & -- & \textcolor{diffbad}{48.2} \\
SFT with replay & designed pool, replay & 3 & 83.3 & \gc{54.7} & \bc{1--2} & \bc{8.8}$^{*}$ & \bc{29.2} & 58.7 & 14.5 & 38.0 & 68.2 & 2043 & \textcolor{diffbad}{28.7} \\
\midrule
GRPO from the base model & RL pool, 48 updates & 3 & 72.2 & \bc{32.5} & \bc{0--2} & \bc{9.5}$^{*}$ & \bc{10.0} & 73.5 & 26.2 & 34.7$^{\ddagger}$ & 64.7 & 1779 & \textcolor{diffbad}{39.8} \\
GRPO from SFT with replay & RL pool, 16 updates & 3 & 86.8 & \gc{57.9} & -- & \bc{16.1}$^{*}$ & \bc{38.3} & 55.1 & 14.5 & 37.6$^{\ddagger}$ & 70.6 & 2325 & \textcolor{diffbad}{28.9} \\
 & RL pool, 32 updates & 3 & 90.9 & \gc{76.0} & -- & \bc{25.9}$^{*}$ & \gc{64.2} & 44.9 & 17.0 & 37.2$^{\ddagger}$ & 57.1 & 660 & \textcolor{diffbad}{14.9} \\
 & RL pool, 48 updates & 3 & 90.4 & \gc{80.1} & \bc{4--6} & \bc{29.4} & \gc{69.2} & 40.2 & 12.1 & 44.2$^{\ddagger}$ & 62.4 & 965 & \textcolor{diffbad}{10.2} \\
OPSD from SFT with replay & RL pool, 32 updates & 3 & 89.2 & \gc{69.6} & -- & \bc{14.4}$^{*}$ & \bc{49.2} & 48.3 & 18.1 & 34.7$^{\ddagger}$ & 61.8 & 2059 & \textcolor{diffbad}{19.6} \\
 & RL pool, 48 updates & 3 & 89.5 & \gc{71.3} & \bc{3} & \bc{18.2}$^{*}$ & \gc{55.8} & 45.7 & 9.4 & 37.2$^{\ddagger}$ & 67.1 & 2243 & \textcolor{diffbad}{18.1} \\
\bottomrule
\end{tabular}
\par\vspace{2pt}
{\raggedright\scriptsize Single values: seed 0; ranges: over runs; $^{*}$mean of three seeds. Hardest: the 24 hardest pairs. Enlarged: 170 hard pairs from 74 rooms, asked forward and inverse. MindCube move: exact. Median tokens: uncapped thoughts. $^{\ddagger}$Not external: trained on MindCube's training split. --: not evaluated.\par}
\end{table*}

\paragraph{The hardest pairs.} The bin edges were set after inspecting the data, and in the largest bin shift size and shared view cannot be separated. The arms that close the gap recover mainly where views overlap (SFT without thinking: 15.1 to 61.3\% from the least to the most shared view).

\paragraph{No pool lifts the hard pairs for free.} Paired on the enlarged set, the shift-balanced pool beats its natural-share control by $+18.3$ [13.8, 22.6] points on hard items and loses $-14.8$ [$-20.2$, $-9.6$] on consistent ones, and the uniform sample beats the designed pool by $+35.7$ and loses $-21.9$. VGGT answers both, so the data do not force this trade.

\paragraph{Stating the turn and the translation.} Writing both motions first, the model states the turn right on 89\% of hard items but the translation on 34\%, and trails SFT without thinking by $-25.3$ [$-32.5$, $-17.8$] points.

\paragraph{MindCube.} MindCube SFT gains $+12.1$ points over the base on hard items and loses $-13.0$ on consistent ones. Conversely, SFT without thinking picks a ``Directly'' option on 114 of 274 move items (base: 10) though the gold is always diagonal. By side, none of the five Qwen3.5-9B arms (base, SFT with and without thinking, Base + GRPO, and SFT with thinking + GRPO) exceeds 50\%.

\paragraph{Answer rewards.} After GRPO from SFT with replay, both answers are right on 60.8\% of conflict pairs but the thought reaches both on only 38.6\%, and on 24.6\% an answer contradicts its own thought (base: 1.8\%). A rebalanced RL pool changed nothing consistently (two seeds); OPSD trails GRPO on the enlarged set at 48 updates ($-9.4$ [$-14.7$, $-4.1$]).

\paragraph{The residual and a second model.} Arms that close the gap no longer tie answers (same side 24.6\% for SFT without thinking, 37.4\% for GRPO from SFT with replay, 85.9\% for the base) but stay weakest in the turn-dominated third (70\% [56, 84] and 63\% [49, 76] against 9\% [2, 17]). On GLM-4.6V-Flash, SFT without thinking lifts that third from 17.9 to 64.3\% and cuts the gap from 17.8 to 9.4 points, while Against $-$ With stays at 21.5 to 38.3 points.

\subsection{Teacher following}
\label{sec:supp-teacher-follow}\label{sec:supp-opsd-read}\label{tab:supp-follow}

\paragraph{Protocol.} Stock Qwen3.5-9B and GLM-4.6V-Flash write eight samples on each of 241 held-out conflict items, and the two side words are read from the top-20 log-probabilities at the commitment token. Only the correct-answer privilege satisfies containment (\cref{prop:supp-screen}). The trained OPSD run uses another teacher, so this read claims no causal link to its outcome.

\paragraph{Results.} With the correct answer, Qwen3.5-9B's accuracy after a wrong-side prefix is 62.8\% against 73.9\% from scratch, mostly because more continuations end without an answer (28.7 against 20.7\%), and the gap between the teacher with and without privilege at the commitment token excludes zero in every conflict cell.

\input{theory_draft/supp_theory-1}

%% file: theory_draft/supp_theory-1.tex
\section{Theory: statements and proofs}
\label{sec:supp-theory}

\subsection{Geometry and the sign rule}
\label{sec:supp-theory-geometry}\label{sec:supp-theory-readers}

Sides are $+1$ right and $-1$ left, and angles are positive to the right. Camera 1 sits at the origin, $X$ right and $Z$ forward; camera 2 has its center at $(t,0,t_Z)$ and is turned by $\psi$ about the vertical axis. A point's \emph{bearing} is its horizontal angle from the optical axis.

\begin{lemma}[Bearing decomposition]
\label{lem:supp-shift}
For a static point in front of both cameras with bearing $\beta_1$ in camera 1, $\beta_2$ in camera 2 and $\beta'$ from the center of camera 2 against the axes of camera 1, $\beta_1-\beta_2=\psi+p$ with $p=\beta_1-\beta'$. For a sideways translation ($t_Z=0$) every such point has a parallax of the side $z$, and on the optical axis $|p|=\arctan(|t|/Z)$ falls to zero with depth.
\end{lemma}

\begin{proof}
Camera 2's axes are camera 1's turned by $\psi$, so $\beta_2=\beta'-\psi$; and $\operatorname{atan2}(X,Z)>\operatorname{atan2}(X-t,Z)$ exactly when $t>0$, for $Z>0$.
\end{proof}

The lemma needs no small motion and reduces to \mcref{eq:theory-shift} on the optical axis for any motion size.

Let $\bar p$ be a mean, with nonnegative weights of the reader's choosing, of the parallax of the attended content, $s=\psi+\bar p$ the net shift with side $\sigma$, and $v=|\psi|-|\bar p|$.

\begin{proposition}[Sign rule, \mcref{prop:theory-sign} restated]
\label{prop:supp-sign}
For a sideways move, $\sigma=\rho=z$ on a consistent pair. On a conflict pair $\sigma=\rho$ when $v>0$ and $\sigma=z$ when $v<0$. For pure rotation $\sigma=\rho$ and for pure translation $\sigma=z$.
\end{proposition}

\begin{proof}
With $\psi=\rho|\psi|$ and $\bar p=z|\bar p|$, $s=\rho(|\psi|+|\bar p|)$ if $\rho=z$ and $s=\rho v$ if $\rho=-z$.
\end{proof}

\subsection{Predictions of the two readers}
\label{sec:supp-theory-pred}\label{sec:supp-theory-design}\label{prop:supp-pred}\label{lem:supp-twovar}\label{lem:supp-identity}

For a one-variable reader of fidelity $c\ge\tfrac12$, P1 to P4 of \mcref{sec:theory-pred} follow from \cref{prop:supp-sign}; for P1, an answer that must differ from $\sigma$ is right with probability at most one half, and with the translation dominating on a share $\mu$ of conflict pairs the gap is $(1-\mu)(2c-1)\ge0$.

\begin{proposition}[Same-side bound of a two-variable reader]
\label{prop:supp-pred2}
A two-variable reader scores at least one half on each question in any bin of motion, depth or content. If its answers on a conflict pair err independently they name the same side with probability $a_T+a_P-2a_Ta_P\le\tfrac12$, where $a_T$ and $a_P$ are the turn and position success probabilities.
\end{proposition}

\begin{proof}
Two answers to a conflict pair name the same side exactly when one is right and the other wrong, and $a+b-2ab$ is nonincreasing in each argument on $[\tfrac12,1]^2$ and equals one half when either is one half.
\end{proof}

\subsection{What an answer reward pays}
\label{sec:supp-theory-reward}\label{sec:whyfail}\label{sec:grpo}\label{tab:supp-pool}\label{prop:supp-flat}\label{lem:supp-decomp}\label{lem:supp-grpo}

\begin{proposition}[One-feature reader]
\label{prop:supp-onefeature}
Suppose the answer depends on the pair only through a binary feature $\sigma$, and in any way on the question $Q$. Let $k_Q(\sigma)$ be the probability that the answer to $Q$ is $\sigma$, $n_Q(\sigma)$ the share of training items of $Q$ with feature $\sigma$, and $\alpha_Q(\sigma)$ the share of them whose correct answer is $\sigma$. The expected answer reward is linear in each $k_Q(\sigma)$ with slope $n_Q(\sigma)\big(2\alpha_Q(\sigma)-1\big)$, and is largest at $k_Q(\sigma)=1$ when $\alpha_Q(\sigma)>\tfrac12$.
\end{proposition}

\begin{proof}
Given $\sigma$ and $Q$ the answer is independent of the correct side, so it is right with probability $k_Q\alpha_Q+(1-k_Q)(1-\alpha_Q)$; sum with weights $n_Q(\sigma)$.
\end{proof}

On the ScanNet part of the RL pool (694 consistent and 694 conflict pairs with two position and one turn question each, 462 pure translation and 232 pure rotation pairs), take $\sigma$ as the net-shift side, right on conflict pairs on a share $\mu$ for position and $1-\mu$ for turn. The summed slopes $924+2776\mu$ and $1620-1388\mu$ are positive for every $\mu$, so this reader's best policy copies the net-shift side into both answers. This is an optimum within the class, not an account of how GRPO moves; if MindCube items share the position copy rate with their net shift on the turn side (assumed), the condition needs the translation to dominate on over 28\% of ScanNet conflict draws.

\subsection{When a privileged teacher follows the prefix}
\label{sec:supp-theory-teacher}\label{prop:supp-signal}

The teacher is the student $p_\theta$ with privileged input $x^+$. At the first side word $a$, after prefix $h$, let $\ell^+(h)$ be its log-odds for the true side over the two side words.

\begin{lemma}[Split of the teacher log-odds]
\label{lem:supp-bayes}
If both side words have positive probability under the teacher's own joint law, then for every $h$ with $p_\theta(h\mid x^+)>0$, $\ell^+(h)=\ell^+_0+\Lambda^+(h)$ with $\Lambda^+(h)=\log\big(p_\theta(h\mid x^+,a=z)/p_\theta(h\mid x^+,a=-z)\big)$ and $\ell^+_0$ the log-odds of the true side under the marginal $p_\theta(a\mid x^+)$.
\end{lemma}

\begin{proof}
Bayes' rule gives $p_\theta(a\mid x^+,h)=p_\theta(a\mid x^+)\,p_\theta(h\mid x^+,a)/p_\theta(h\mid x^+)$. Take the log ratio for $a=\pm z$.
\end{proof}

\begin{proposition}[Screening off]
\label{prop:supp-screen}
If $x$ is fixed by $x^+$ and we draw $h$ from $p_\theta(\cdot\mid x)$ with randomness independent of $(z,x^+)$ given $x$ (containment), $P(z\mid x^+,h)=P(z\mid x^+)$.
\end{proposition}

\begin{proof}
The joint law factorizes as $P(z,x^+)\,p_\theta(h\mid x)$, whose second factor does not involve $z$ given $x^+$.
\end{proof}

A prefix with no evidence about the true side still flips the teacher when $\Lambda^+(h)<-\ell^+_0$ (cf.~\cite{xu2026pass,zhu2026many}).